%% file: main.tex
\pdfoutput=1
\documentclass[10pt,twocolumn,letterpaper]{article}
\usepackage[T1]{fontenc}
\ifdefined\pdfminorversion
\fi

\usepackage[pagenumbers]{cvpr} 
\usepackage{colortbl}
\definecolor{oursbg}{RGB}{233,232,255}

\usepackage[skins,breakable]{tcolorbox}
\usepackage{graphicx}

\usepackage{adjustbox}
\usepackage{enumitem}
\usepackage{multirow} 
\usepackage{caption}
\usepackage{tabularx}
\usepackage{makecell}  

\definecolor{ccr}{RGB}{10,110,150}  

\usepackage{amsmath}
\usepackage{pifont}

\input{preamble}
\definecolor{cvprblue}{rgb}{0.21,0.49,0.74}
\usepackage[breaklinks,colorlinks,allcolors=cvprblue]{hyperref}
\hypersetup{
    pdftitle={POT-RAG: Patch-Level Optimal Transport for Retrieval-Augmented Long Video Generation},
    pdfauthor={Zhizun Zeng, Dongsheng Wang, Dandan Guo, Miaoge Li}
}

\def\confName{CVPR}
\def\confYear{2027}

\title{POT-RAG: Patch-Level Optimal Transport for Retrieval-Augmented \\Long Video Generation}

\author{%
Zhizun Zeng\textsuperscript{1}\quad
Dongsheng Wang\textsuperscript{1}\quad
Dandan Guo\textsuperscript{2}\quad
Miaoge Li\textsuperscript{3}\\
\textsuperscript{1}Shenzhen University\quad
\textsuperscript{2}Jilin University\quad
\textsuperscript{3}Hong Kong Polytechnic University
}

\begin{document}
\ifdefined\XeTeXversion
    
\fi
\raggedbottom
\hfuzz=0.1pt
\vfuzz=0.1pt
\binoppenalty=10000
\relpenalty=10000
\maketitle
\input{sec/0_abstract}
\input{sec/1_intro}
\input{sec/2_related_work}
\input{sec/3_method}
\input{sec/4_experiments}

\input{sec/5_ablation}
\input{sec/6_conclusion}
\section*{LLM Usage Statement}
We used large language models, including OpenAI GPT-6, to assist with manuscript preparation, primarily for grammar correction, typo detection, sentence restructuring, and improving writing clarity. We also used OpenAI Codex for code implementation assistance and debugging during the development process. All research ideas, algorithmic designs, and methodological contributions were independently developed by the authors without LLM assistance. We reviewed and verified the LLM-assisted content and take full responsibility for the scientific claims, experimental results, and implementation presented in this paper.

{
    \small
    \bibliographystyle{ieeenat_fullname}
    \bibliography{main}
}

\input{sec/X_suppl}

\end{document}

%% file: sec/0_abstract.tex
\begin{abstract}
Retrieval-augmented (RAG) long video generation has recently attracted increasing attention for its ability to maintain temporal coherence by incorporating relevant historical information under a limited context budget. However, existing learning-based retrieval approaches often rely on frame-level representations and carefully designed training objectives, potentially overlooking fine-grained spatiotemporal information and introducing dependence on task-specific supervision. In this paper, we propose \texttt{POT-RAG}, a training-free retrieval framework that leverages \textbf{P}atch-level \textbf{O}ptimal \textbf{T}ransport (OT) to construct informative queries for long video generation. Our key insight is that effective historical retrieval should capture both fine-grained local visual details and their temporal evolution across recent frames rather than relying solely on global frame-level representations. Specifically, \texttt{POT-RAG} takes the earliest frame in the recent window as an initial spatial anchor and progressively establishes patch-level correspondences with subsequent frames in chronological order through temporally modulated OT. At each fusion step, source patches are partitioned by peak transport confidence into strongly matched patches---which update the evolving virtual frame via load-normalized aggregation---and low-confidence residual patches preserved directly as novel visual evidence. Finally, the initial anchor, retained residual patches, and updated virtual frame are concatenated along the token dimension, mean-pooled, and projected by the frozen retrieval autoencoder into a query without additional retriever training. Extensive experiments on 128 MovieGenBench prompts across three autoregressive backbones and qualitative results demonstrate the strong long-horizon video generation performance of the proposed framework.
The project page is at \mbox{\url{https://POT-RAG.github.io/POT-RAG/}.}
\end{abstract}

%% file: sec/1_intro.tex
\section{Introduction}
\label{sec:intro}

\begin{figure}[t]
    \centering
    \includegraphics[width=\columnwidth]{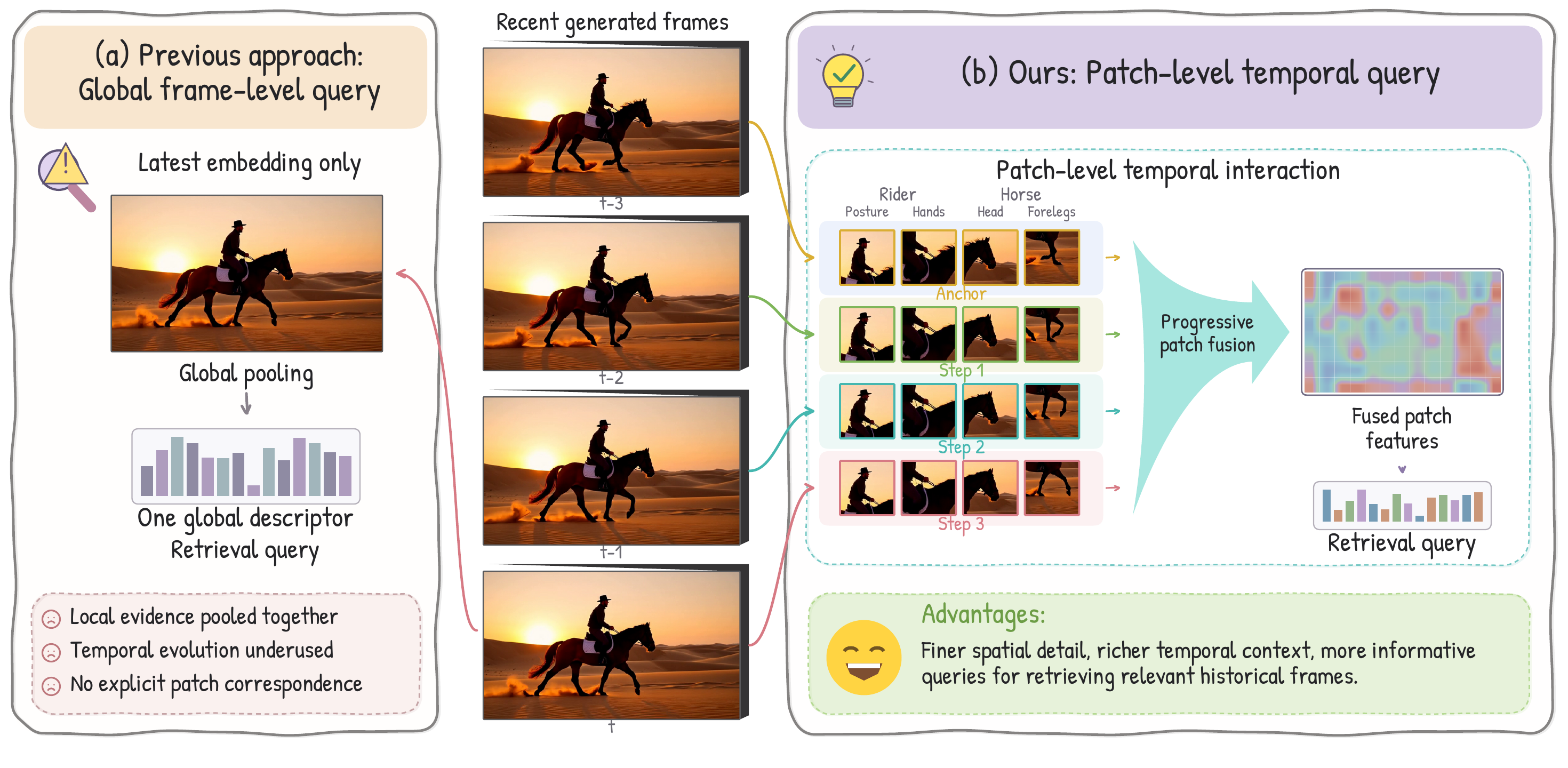}
    \caption{
        Motivation of \texttt{POT-RAG}.
        (a) A global query summarizes only the latest frame.
        (b) Progressive optimal transport aligns and aggregates patch features
        across recent frames to capture finer spatial detail
        and richer temporal context for historical retrieval.
    }
    \label{fig:potrag_motivation}
\end{figure}

Recent advances in video generation have demonstrated remarkable capabilities in synthesizing realistic and temporally coherent short clips~\cite{videogpt2021,magvit2023,sora2024,cogvideox2024}. However, extending video generation to longer horizons remains challenging, as subjects, objects, and scene layouts must remain consistent over time~\cite{streamingt2v2025,rollingforcing2025,selfforcingplus2025}. Autoregressive video generation provides a practical solution by progressively generating video segments conditioned on previously generated content~\cite{diffusionforcing2024,magi2025,stargen2025}. Nevertheless, due to limited computational budgets, existing methods typically retain only a small window of recent frames, causing earlier visual information to become inaccessible as generation proceeds. Once subjects or scenes reappear, the absence of relevant historical context may lead to appearance drift, inconsistent object states, and accumulated generation errors. To address this challenge, retrieval-augmented generation (RAG) has emerged as a promising approach that selectively incorporates relevant historical frames into the generation process~\cite{rag_lewis2020,realm2020,retro2022,longlive_rag,framemorrow}. The effectiveness of RAG therefore hinges on identifying the most informative historical frames for subsequent generation.

Existing methods have explored various strategies to preserve historical information for long video generation. Attention-sink methods retain fixed early frames as visual anchors~\cite{attentionsink2024,dysink}, while positional extrapolation extends the effective temporal context of video generators~\cite{rope2024,riflex2025,infinityrope2025}. Memory compression methods summarize historical observations into compact tokens or recurrent representations~\cite{deepforcing2025,videossm2025,memrope2026,moviechat2024,quantwm2026,h2o2023}. More recently, learning-based retrieval methods have been developed to dynamically select relevant historical information~\cite{causalforcing2026,contextmemory2025,vmem2025,frameoracle2025,framevoyager2025}. For instance, LongLive-RAG~\cite{longlive_rag} learns discriminative retrieval embeddings through specialized training objectives, while FrameMorrow~\cite{framemorrow} predicts prospective tokens to identify future-relevant historical frames. Despite their promising performance, these approaches require task-specific training to construct retrieval representations, potentially limiting their flexibility across different generation scenarios. Moreover, their global frame-level representations may obscure fine-grained visual details, making it difficult to capture the distinct changes of individual objects across recent frames.

Our key observation is that informative historical retrieval requires capturing both the visual details and temporal evolution of recent frames. While individual frames provide information about object appearances and scene structures, their temporal relationships reveal changes in object states, spatial positions, and motion patterns. Ideally, we aim to construct a temporally enriched representation that integrates these complementary observations, providing a more informative query for historical retrieval. Importantly, rather than relying solely on global frame-level representations, we explore patch-level modeling to preserve fine-grained local features and capture object-specific changes across recent frames, such as the motion of the horse's hooves illustrated in Fig.~\ref{fig:potrag_motivation}.

To this end, we propose \texttt{POT-RAG}, a training-free retrieval framework that constructs informative historical retrieval queries through progressive patch-level optimal transport (OT). Specifically, \texttt{POT-RAG} extracts pre-pooling spatial patch embeddings from the frozen retrieval autoencoder across recent completed latent frames and models each frame as a discrete distribution in the feature space. Since corresponding visual regions may occupy different spatial locations across frames, directly aggregating patch features at identical positions may introduce spatial misalignment. To address this issue, we formulate an entropy-regularized OT problem to establish fine-grained correspondences between visual patches across frames. Furthermore, we incorporate temporal distance into the shifted semantic transport cost through a scaling factor, adaptively sharpening patch correspondences as the temporal distance increases.

Building upon these patch-level correspondences, \texttt{POT-RAG} initializes a virtual frame with the earliest frame in the recent window and sequentially integrates subsequent frames in chronological order. At each fusion step, source patches are partitioned via a quantile threshold on their peak row-normalized transport probabilities: strongly matched patches update the evolving virtual frame through load-normalized aggregation, while low-confidence source patches are retained directly as complementary residual tokens. After processing the window, the initial anchor, retained residual tokens, and final updated virtual frame are concatenated along the token dimension, mean-pooled, and mapped through the frozen retrieval autoencoder projector with $\ell_2$ normalization, enabling effective historical retrieval without additional retriever training.

We evaluate \texttt{POT-RAG} on 128 MovieGenBench prompts across three autoregressive backbones and generation lengths of 30s, 60s, and 120s. \texttt{POT-RAG} achieves the best average VBench-Long rank~\cite{vbench2024} on all three backbones at 30s and on two of the three backbones at both 60s and 120s, while improving segment-wise CLIP~\cite{clip2021} alignment across all three backbones (with lower Dynamic Degree in some settings). Our main contributions are summarized as follows:

\begin{itemize}
    \item We propose \texttt{POT-RAG}, a training-free retrieval framework that constructs informative historical retrieval queries by integrating fine-grained patch-level visual evidence across recent frames, without additional retriever training.
    \item We develop a progressive patch-level OT fusion strategy with temporally modulated transport cost, confidence-based merge/keep splitting, and load-normalized anchor updates to preserve both aligned temporal context and unaligned residual details.
    \item We conduct extensive experiments across three autoregressive video generation backbones and horizons up to 120s, demonstrating the effectiveness of \texttt{POT-RAG} through quantitative evaluations, ablation studies, and transport-map visualizations.
\end{itemize}

%% file: sec/2_related_work.tex
\section{Related Work}
\label{sec:related_work}

\subsection{Long-Horizon Video Generation and Historical Information Selection}
Recent advances in autoregressive (AR) video generation have enabled continuous video synthesis through causal generation and self-generated context modeling~\cite{causvid,self_forcing,longlive,longlive2_2026,streamingt2v2025,rollingforcing2025}. Representative methods, such as CausVid~\cite{causvid}, Self-Forcing~\cite{self_forcing}, and LongLive~\cite{longlive}, improve generation efficiency, temporal consistency, and streaming capabilities. However, their limited context windows make it challenging to maintain visual consistency over extended generation horizons.

To overcome this limitation, recent approaches have explored different mechanisms for accessing historical information. Memory-based methods preserve historical context through dynamic attention sinks~\cite{dysink,dualgran2026,layerrecall2026,onestory2026,storymem2025,matrixgame2026,shotstream2026}, compressed representations~\cite{deepforcing2025,videossm2025,memrope2026,framefusion2025,holitom2025,fastvid2025,dycoke2025}, or selective cache management~\cite{pafukv,future_forcing}. Alternatively, retrieval-based approaches dynamically recover relevant historical observations using visual similarity~\cite{longlive_rag}, textual guidance~\cite{memflow,memento}, or action and geometric information~\cite{memworld}. More recent methods further improve retrieval through learned representations, including discriminative embeddings~\cite{longlive_rag} and future-aware prospective tokens~\cite{framemorrow}. Although LongLive-RAG learns retrieval embeddings and FrameMorrow predicts prospective query tokens, these approaches do not explicitly construct retrieval queries by progressively aligning and aggregating patch-level information across recent frames. In contrast, \texttt{POT-RAG} addresses this query-construction problem through progressive patch-level OT fusion, combining aligned virtual-frame updates with retained residual tokens for historical retrieval.

\subsection{Optimal Transport}
Optimal transport (OT) provides a principled framework for measuring distances and establishing correspondences between probability distributions. By considering the global distribution of transport mass and the underlying feature-space geometry, OT has been widely applied to domain adaptation~\cite{redko2019optimal}, cross-modal alignment~\cite{lee2019hierarchical,chen2020graph}, and visual representation learning~\cite{frogner2015wasserstein,li2023patchct}. Entropy-regularized OT further enables efficient approximation of transport plans through the Sinkhorn algorithm~\cite{peyre2019ot}. Recently, OT has also been explored for visual token aggregation. AOT employs intra-frame and inter-frame optimal transport to aggregate visual tokens~\cite{aot}. Building on its inter-frame OT formulation, \texttt{POT-RAG} progressively aggregates patch-level information across recent frames to construct informative retrieval queries for long video generation. Specifically, \texttt{POT-RAG} establishes patch-level transport correspondences forward in chronological order from the earliest frame in the recent window, combining the initial anchor, retained low-confidence residual patches, and the updated virtual frame into a unified query representation for historical retrieval.

%% file: sec/3_method.tex
\section{Method}
\label{sec:method}

\begin{figure*}[!t]
    \centering
    \includegraphics[width=\textwidth,height=.56\textheight,keepaspectratio]{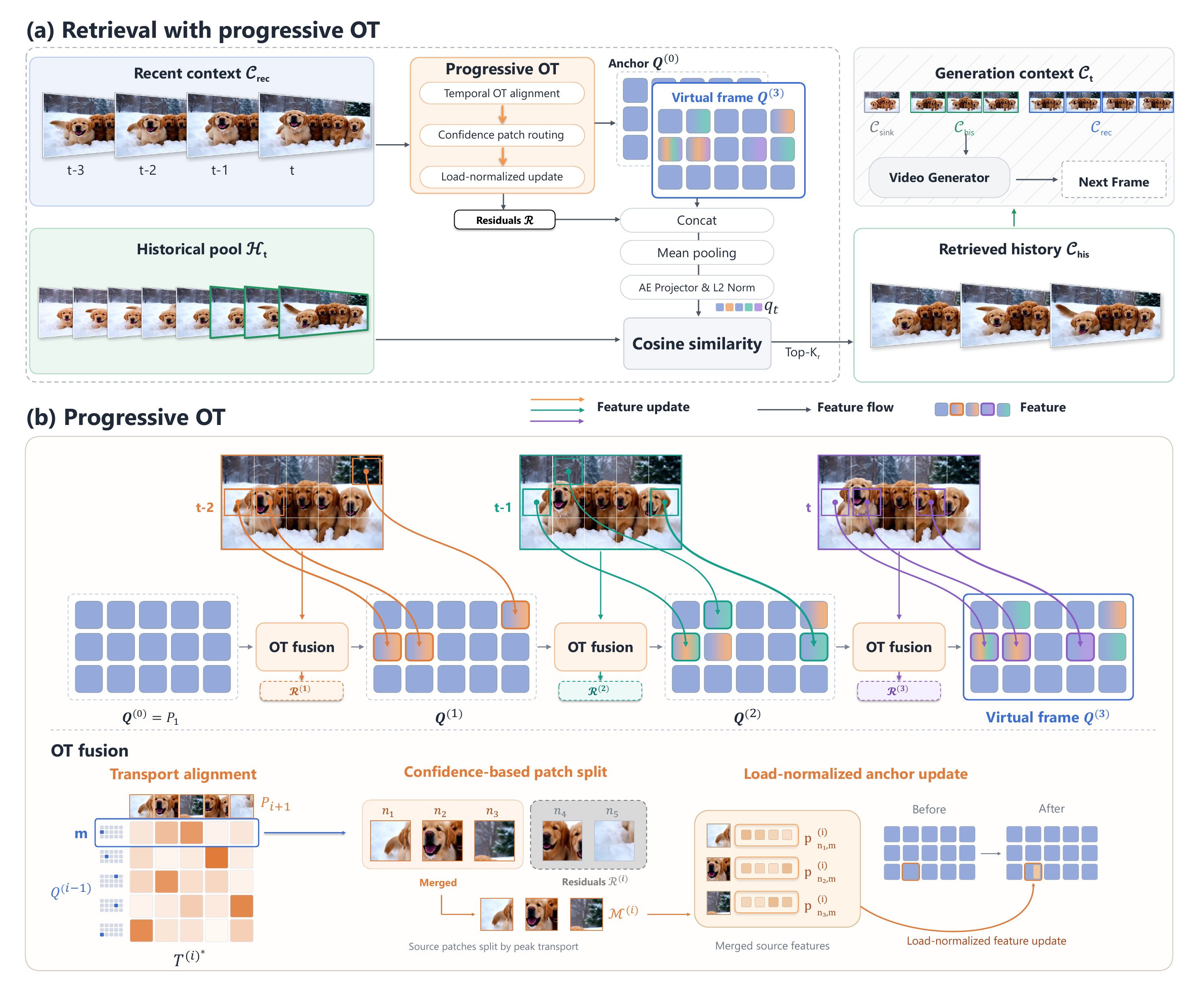}
    \caption{Overview of the proposed \texttt{POT-RAG} framework.
    \textbf{(a)} Recent latent frames are fused via progressive optimal transport; the initial anchor $P_1$, retained residual patches $\mathcal{R}$, and final updated virtual frame $Q^{(W-1)}$ are concatenated along the token dimension, mean-pooled, and projected by the frozen retrieval autoencoder into query $q_t$.
    \textbf{(b)} Starting from the earliest recent frame $Q^{(0)}=P_1$, subsequent frames are aligned in chronological order through OT, split by transport confidence into merged and retained residual patches, and aggregated via load-normalized updates.}
    \label{fig:pot_rag_framework}
\end{figure*}

\texttt{POT-RAG} augments autoregressive video generation with training-free historical retrieval. At each generation block, it extracts spatial patch representations from the frozen retrieval autoencoder across the $W$ most recent completed latent frames, takes the earliest frame in the window as a spatial anchor, and progressively aligns subsequent frames in chronological order through optimal transport (OT). By combining the initial anchor, low-confidence residual source patches, and the progressively updated virtual frame, \texttt{POT-RAG} constructs an informative retrieval query without training additional parameters. We formulate the generation and retrieval setting in Sec.~\ref{sec:problem} and detail progressive patch-level OT fusion in Sec.~\ref{sec:virtual_frame}.

\subsection{Problem Formulation \texorpdfstring{\&}{and} Preliminary}
\label{sec:problem}

Given a pretrained autoregressive video generator $G_\theta$, let $I_1,\ldots,I_t$ denote the latent frames generated up to step $t$. Omitting the textual condition for brevity, the generator predicts the next frame or block conditioned on a bounded context $\mathcal{C}_t$ containing at most $B$ frames ($|\mathcal{C}_t|\leq B$):
\begin{equation}
    I_{t+1} = G_\theta(\mathcal{C}_t).
    \label{eq:baseline}
\end{equation}
Conventional sliding-window inference retains only fixed early sink frames $\mathcal{C}_{\text{sink}}$ and the $K = B - |\mathcal{C}_{\text{sink}}|$ most recent frames $\mathcal{C}_{\text{rec}}$:
\begin{equation}
    \mathcal{C}_t = [\mathcal{C}_{\text{sink}}, \mathcal{C}_{\text{rec}}].
    \label{eq:sliding_window}
\end{equation}
Once earlier frames are evicted from the active attention window, they cannot be revisited, causing appearance drift and accumulated errors over extended horizons.

Retrieval-augmented generation (RAG) alleviates this bottleneck by dynamically retrieving $K_r$ relevant historical entries $\mathcal{C}_{\text{his}}$ from the evicted history pool $\mathcal{H}_t$:
\begin{equation}
    \mathcal{C}_t = [\mathcal{C}_{\text{sink}}, \mathcal{C}_{\text{his}}, \mathcal{C}_{\text{rec}}].
    \label{eq:rag_context}
\end{equation}
The history pool is
\[
    \mathcal{H}_t = \{I_i \mid |\mathcal{C}_{\text{sink}}| < i \leq t - K - K_e\},
\]
where $K_e$ denotes the recency-guard margin excluding the most recently evicted frames adjacent to $\mathcal{C}_{\text{rec}}$. Given a retrieval query $q_t$, top-$K_r$ historical frames are selected via cosine similarity:
\begin{equation}
    \mathcal{C}_{\text{his}} = \operatorname{TopK}_{I_i \in \mathcal{H}_t}\!\left(s(q_t, I_i),\, K_r\right),
    \label{eq:rag_retrieval}
\end{equation}
and their cached key-value representations are injected into the generator context with online rotary position embeddings. Unlike prior learning-based retrievers~\cite{longlive_rag, framemorrow}, we construct $q_t$ in a completely training-free manner.

\subsection{\texorpdfstring{\texttt{POT-RAG}}{POT-RAG}: Patch-level OT-based RAG}
\label{sec:virtual_frame}

As illustrated in Fig.~\ref{fig:pot_rag_framework}, \texttt{POT-RAG} operates directly on the pre-pooling spatial feature maps of the frozen retrieval autoencoder (AE) over the $W$ most recent completed latent frames $\{P_1,\ldots,P_W\}$ in chronological order.

\paragraph{Patch-level Frame Representation.}
Let $\mathbf{H}_i \in \mathbb{R}^{N \times d}$ denote the spatial patch embeddings of the $i$-th recent frame extracted immediately before global average pooling in the frozen AE encoder, where $N$ is the number of spatial patches and $d$ is the bottleneck channel dimension. We model each frame $P_i$ and the evolving virtual frame $Q$ as discrete empirical distributions over their patch embeddings:
\begin{equation}
    P_i = \sum_{n=1}^{N}\frac{1}{N}\delta_{\mathbf{e}_{i,n}},
    \qquad
    Q = \sum_{m=1}^{N}\frac{1}{N}\delta_{\mathbf{e}_m},
    \label{eq:patch_distribution}
\end{equation}
where $\mathbf{e}_{i,n}, \mathbf{e}_m \in \mathbb{R}^d$ denote patch embeddings and $\delta_{\mathbf{e}}$ is the Dirac measure centered at $\mathbf{e}$. We assign uniform weights to all patches and initialize the virtual frame with the earliest frame in the recent window, $Q^{(0)} = P_1$, then progressively fuse $P_2,\ldots,P_W$ forward in time.

\paragraph{Progressive OT-Guided Patch Fusion.}
At fusion step $i \in \{1,\ldots,W-1\}$, we establish patch-level correspondences between source frame $P_{i+1}$ and the evolving virtual frame $Q^{(i-1)}$ by solving an entropy-regularized OT problem~\cite{peyre2019ot}:
\begin{equation}
    \mathbf{T}^{(i)*} = \arg\min_{\mathbf{T}\in\Pi(\boldsymbol{\mu},\boldsymbol{\nu})}
    \bigl[\langle \mathbf{T},\mathbf{C}^{(i)}\rangle - \varepsilon H(\mathbf{T})\bigr].
    \label{eq:progressive_ot}
\end{equation}
The feasible set is
\[
    \Pi(\boldsymbol{\mu},\boldsymbol{\nu})
    = \{\mathbf{T}\geq 0 \mid \mathbf{T}\mathbf{1}_N=\boldsymbol{\mu},\;
    \mathbf{T}^{\top}\mathbf{1}_N=\boldsymbol{\nu}\},
\]
where $\mathbf{T}\in\mathbb{R}_+^{N\times N}$ is the transport plan, $\varepsilon>0$ controls entropic regularization, $H(\mathbf{T})=-\sum_{n,m}T_{nm}\log T_{nm}$, and $\boldsymbol{\mu}=\boldsymbol{\nu}=\frac{1}{N}\mathbf{1}_N$.

To incorporate temporal distance from the initial anchor $P_1$, we construct a temporally modulated transport cost matrix:
\begin{equation}
    C_{nm}^{(i)} = g_i \left(\tilde{C}_{nm}^{\mathrm{sem}} - \min_{n',m'}\tilde{C}_{n'm'}^{\mathrm{sem}}\right).
    \label{eq:temporal_cost}
\end{equation}
The semantic cost is
\[
    \tilde{C}_{nm}^{\mathrm{sem}} = 1 -
    \frac{\langle \mathbf{e}_{i+1,n}, \mathbf{e}_m^{(i-1)}\rangle}
    {\|\mathbf{e}_{i+1,n}\|_2 \|\mathbf{e}_m^{(i-1)}\|_2}.
\]
Here $g_i = 1 - \exp\!\left(-\frac{i^2}{2\sigma^2}\right)$, and $\sigma$ controls the temporal growth rate. Scaling the shifted semantic cost by $g_i$ induces an effective entropy coefficient $\varepsilon_i = \frac{\varepsilon}{g_i}$ that decreases as the temporal distance $i$ grows, encouraging sharper patch correspondences across larger time gaps. Eq.~\eqref{eq:progressive_ot} is solved via Sinkhorn iterations in FP32 precision.

\paragraph{Confidence-Based Patch Splitting and Load-Normalized Update.}
Given $\mathbf{T}^{(i)*}$, we normalize each source patch's transport distribution across anchor patches:
\begin{equation}
    p_{n,m}^{(i)} = \frac{T_{nm}^{(i)*}}{\sum_{k=1}^{N} T_{nk}^{(i)*}}.
    \label{eq:row_norm}
\end{equation}
Let $p_{n,\max}^{(i)} = \max_{m \in \{1,\ldots,N\}} p_{n,m}^{(i)}$ denote the peak correspondence.
Source patches with low peak correspondence represent novel or unaligned visual evidence that should be preserved directly rather than averaged into existing anchors. Specifically, let $\tau_q^{(i)}$ denote the $\rho$-quantile of $\{p_{n,\max}^{(i)}\}_{n=1}^N$ with retention ratio $\rho \in (0,1)$ (default $\rho=0.3$). We partition source patches into a retained residual set $\mathcal{K}^{(i)} = \{n \mid p_{n,\max}^{(i)} < \tau_q^{(i)}\}$ and a merged set $\mathcal{M}^{(i)} = \{1,\ldots,N\}\setminus \mathcal{K}^{(i)}$. Patches in $\mathcal{K}^{(i)}$ are kept as residual tokens $\mathcal{R}^{(i)} = \{\mathbf{e}_{i+1,n} \mid n \in \mathcal{K}^{(i)}\} \in \mathbb{R}^{|\mathcal{K}^{(i)}|\times d}$, while patches in $\mathcal{M}^{(i)}$ update the virtual frame via load-normalized aggregation:
\begin{equation}
    \mathbf{e}_m^{(i)} = \frac{\mathbf{e}_m^{(i-1)} + \lambda \sum_{n \in \mathcal{M}^{(i)}} p_{n,m}^{(i)}\mathbf{e}_{i+1,n}}{1 + \lambda \sum_{n \in \mathcal{M}^{(i)}} p_{n,m}^{(i)}},
    \label{eq:virtual_frame_update}
\end{equation}
where $\lambda > 0$ controls the fusion step size and the denominator normalizes each anchor by its received transport load.

\paragraph{Query Construction.}
After $W-1$ chronological fusion steps, all token subsets share the same channel dimension $d$, so we concatenate the initial anchor tokens $P_1 \in \mathbb{R}^{N \times d}$, the retained residual tokens $\{\mathcal{R}^{(i)}\}_{i=1}^{W-1}$, and the final updated virtual frame $Q^{(W-1)} \in \mathbb{R}^{N \times d}$ along the token-sequence dimension:
\begin{equation}
    \mathcal{U}_t = \operatorname{Concat}\!\big(P_1, \mathcal{R}^{(1)}, \ldots, \mathcal{R}^{(W-1)}, Q^{(W-1)}\big).
    \label{eq:token_concat}
\end{equation}
The resulting token matrix $\mathcal{U}_t$ is in $\mathbb{R}^{L_t \times d}$, where $L_t = 2N + \sum_{i=1}^{W-1}|\mathcal{K}^{(i)}|$. Finally, $\mathcal{U}_t$ is averaged across all $L_t$ tokens, projected by the frozen AE linear layer $W_{\mathrm{fc}}$, and $\ell_2$-normalized to yield $q_t = \mathrm{Norm}(W_{\mathrm{fc}}\,\mathrm{Mean}(\mathcal{U}_t))$, which is directly used in Eq.~\eqref{eq:rag_retrieval} for historical retrieval.

%% file: sec/4_experiments.tex
\section{Experiments}
\label{sec:experiments}

\begin{table*}[!t]
\centering
\caption{VBench-Long results for 30s and 60s
video generation on 128 MovieGenBench prompts.
VBench-Long results for 120s video generation are reported in Appendix
Table~\ref{tab:supp_120s}.
Each block compares long-context methods on one backbone.
Average rank is computed over six metrics with average-tie handling
on the reported scores.
Bold and underline mark the best and second-best distinct values
within each block.
Shaded rows denote \texttt{POT-RAG}.}
\label{tab:vbench_long}
\small
\setlength{\tabcolsep}{3pt}
\renewcommand{\arraystretch}{0.92}
\begin{tabularx}{\textwidth}{l*{7}{>{\centering\arraybackslash}X}}
\hline
\multirow{2}{*}{Method}
& Subject & Background & Motion & Dynamic
& Aesthetic & Imaging & Avg. \\
& Consistency $\uparrow$
& Consistency $\uparrow$
& Smoothness $\uparrow$
& Degree $\uparrow$
& Quality $\uparrow$
& Quality $\uparrow$
& Rank $\downarrow$ \\
\hline

\multicolumn{8}{c}{\textit{30s generation}} \\
\hline
Self-Forcing
& 96.21 & 95.39 & 98.39 & \textbf{52.03} & 56.69 & 63.31 & 4.00 \\

+ $\infty$-RoPE
& 97.32 & 96.38 & 98.59 & \underline{46.82} & 56.78 & 63.93 & 2.83 \\

+ Deep Forcing
& 97.04 & 96.02 & 98.57 & 38.85 & 56.44 & 61.91 & 4.50 \\

+ LongLive-RAG
& \underline{97.57} & \underline{96.56} & \textbf{98.76} & 42.24 & \underline{57.17} & \underline{65.43} & \underline{2.17} \\

\rowcolor{oursbg}

+ \texttt{POT-RAG} (Ours)
& \textbf{97.83} & \textbf{96.72} & \underline{98.65} & 45.37 & \textbf{57.65} & \textbf{66.70} & \textbf{1.50} \\
\hline
LongLive
& 97.35 & 96.15 & 98.70 & 44.74 & \textbf{59.38} & 68.15 & 3.33 \\

+ $\infty$-RoPE
& 97.27 & 96.19 & 98.68 & \underline{48.18} & 58.69 & 67.99 & 4.00 \\

+ Deep Forcing
& 97.52 & \underline{96.43} & \textbf{98.82} & 41.46 & 59.00 & 67.61 & 3.33 \\

+ LongLive-RAG
& \underline{97.53} & 96.39 & \underline{98.77} & 44.84 & 59.24 & \underline{68.42} & \underline{2.50} \\

\rowcolor{oursbg}

+ \texttt{POT-RAG} (Ours)
& \textbf{97.70} & \textbf{96.57} & 98.67 & \textbf{50.94} & \underline{59.35} & \textbf{68.83} & \textbf{1.83} \\
\hline
Causal-Forcing
& 94.60 & 94.68 & 96.56 & 73.96 & 54.58 & 65.53 & 4.00 \\

+ $\infty$-RoPE
& 93.93 & 94.11 & 96.21 & \textbf{90.83} & \underline{55.42} & 68.26 & 3.17 \\

+ Deep Forcing
& 93.52 & 93.86 & 95.84 & \underline{84.79} & 55.03 & 66.07 & 4.17 \\

+ LongLive-RAG
& \underline{95.43} & \underline{94.79} & \underline{97.16} & 82.29 & \textbf{57.31} & \textbf{70.07} & \underline{1.92} \\

\rowcolor{oursbg}

+ \texttt{POT-RAG} (Ours)
& \textbf{95.99} & \textbf{95.55} & \textbf{97.34} & 81.30 & \textbf{57.31} & \underline{69.34} & \textbf{1.75} \\
\hline

\multicolumn{8}{c}{\textit{60s generation}} \\
\hline
Self-Forcing
& 95.84 & 95.27 & 98.20 & \underline{51.72} & 56.05 & 62.22 & 5.17 \\

+ $\infty$-RoPE
& 97.24 & 96.24 & 98.58 & 46.64 & 56.09 & 63.28 & 4.00 \\

+ Deep Forcing
& 96.08 & 95.38 & 98.24 & 41.44 & 56.68 & 60.81 & 5.17 \\

+ LongLive-RAG
& 97.60 & \underline{96.51} & \underline{98.70} & 44.69 & \underline{57.19} & 64.97 & 2.67 \\

+ FRAMEMORROW
& \textbf{97.71} & 96.45 & 98.60 & \textbf{64.56} & \textbf{57.27} & \textbf{68.47} & \textbf{1.67} \\

\rowcolor{oursbg}

+ \texttt{POT-RAG} (Ours)
& \underline{97.66} & \textbf{96.56} & \textbf{98.72} & 43.93 & 56.88 & \underline{66.09} & \underline{2.33} \\
\hline
LongLive
& 97.13 & 95.89 & 98.61 & 44.56 & 58.17 & 67.56 & 4.67 \\

+ $\infty$-RoPE
& 97.00 & 95.85 & 98.53 & \textbf{53.36} & 57.48 & 66.94 & 5.08 \\

+ Deep Forcing
& 97.17 & 96.04 & \underline{98.73} & 45.13 & 57.48 & 67.27 & 4.25 \\

+ LongLive-RAG
& \underline{97.32} & 96.08 & 98.62 & 49.90 & \underline{58.30} & 67.79 & 3.08 \\

+ FRAMEMORROW
& \underline{97.32} & \underline{96.17} & \textbf{98.75} & 50.42 & \textbf{58.75} & \underline{67.82} & \underline{2.00} \\

\rowcolor{oursbg}

+ \texttt{POT-RAG} (Ours)
& \textbf{97.50} & \textbf{96.43} & 98.60 & \underline{51.33} & \textbf{58.75} & \textbf{68.57} & \textbf{1.92} \\
\hline
Causal-Forcing
& 93.52 & 94.12 & 95.74 & 72.32 & 51.24 & 62.30 & 5.83 \\

+ $\infty$-RoPE
& 93.81 & 93.78 & 96.09 & \textbf{92.47} & 54.42 & 67.50 & 4.17 \\

+ Deep Forcing
& 94.27 & 94.18 & \underline{96.62} & 78.59 & 52.12 & 64.25 & 4.17 \\

+ LongLive-RAG
& 94.29 & 94.24 & 96.48 & 88.20 & 54.95 & 68.16 & 3.17 \\

+ FRAMEMORROW
& \underline{94.54} & \underline{94.28} & 96.59 & \underline{89.74} & \underline{56.27} & \underline{68.76} & \underline{2.17} \\

\rowcolor{oursbg}

+ \texttt{POT-RAG} (Ours)
& \textbf{96.03} & \textbf{95.56} & \textbf{97.31} & 78.67 & \textbf{56.93} & \textbf{69.59} & \textbf{1.50} \\
\hline
\end{tabularx}
\end{table*}

\subsection{Experimental Setup}
\label{sec:exp_setup}

\noindent\textbf{Benchmarks and Metrics.}
Following LongLive-RAG~\cite{longlive_rag}, we evaluate
\texttt{POT-RAG} on 128 MovieGenBench prompts under three
generation lengths: 30s, 60s, and 120s. We adopt VBench-Long~\cite{vbench2024}
to assess six aspects of video generation quality, including
subject consistency~\cite{dino2021}, background consistency, motion smoothness,
dynamic degree, aesthetic quality, and imaging quality.
We additionally report the average rank across these metrics
to summarize overall performance.

\noindent\textbf{Backbones and Baselines.}
We evaluate \texttt{POT-RAG} on three autoregressive video
generation backbones: Self-Forcing, LongLive, and Causal-Forcing.
Following the experimental protocol of LongLive-RAG~\cite{longlive_rag},
we compare against the original generation backbones, positional
extrapolation ($\infty$-RoPE), memory compression (Deep Forcing),
and retrieval-based approaches (LongLive-RAG and FrameMorrow).
All comparisons are conducted under a matched context budget.

\noindent\textbf{Implementation Details.}
We follow the generation and evaluation settings of
LongLive-RAG~\cite{longlive_rag} and construct retrieval
queries directly from the frozen retrieval autoencoder without
additional retriever training. Unless otherwise specified,
the temporal fusion window of \texttt{POT-RAG} is set to $W=4$
completed latent frames. We set the residual-patch keep ratio
$\rho=0.3$ in Eq.~\eqref{eq:row_norm}, $\varepsilon=0.1$ in
Eq.~\eqref{eq:progressive_ot}, $\lambda=1.0$ in
Eq.~\eqref{eq:virtual_frame_update}, and $\sigma=1.5$ in
Eq.~\eqref{eq:temporal_cost}. We retrieve the top six historical
entries via cosine similarity (excluding the $K_e=5$ most recently
evicted frames) and inject their cached historical KV representations
into the generator context. Following LongLive-RAG, we fix the
12-frame attention budget as $|\mathcal{C}_{\text{sink}}|=1$,
$|\mathcal{C}_{\text{his}}|=6$, and $|\mathcal{C}_{\text{rec}}|=5$
in Eq.~\eqref{eq:rag_context}.
The detailed experimental setup is provided in Section~\ref{sec:supp_setup}.
Table~\ref{tab:supp_config} summarizes the default settings.

\begin{figure*}[!t]
\centering
\includegraphics[width=\textwidth]{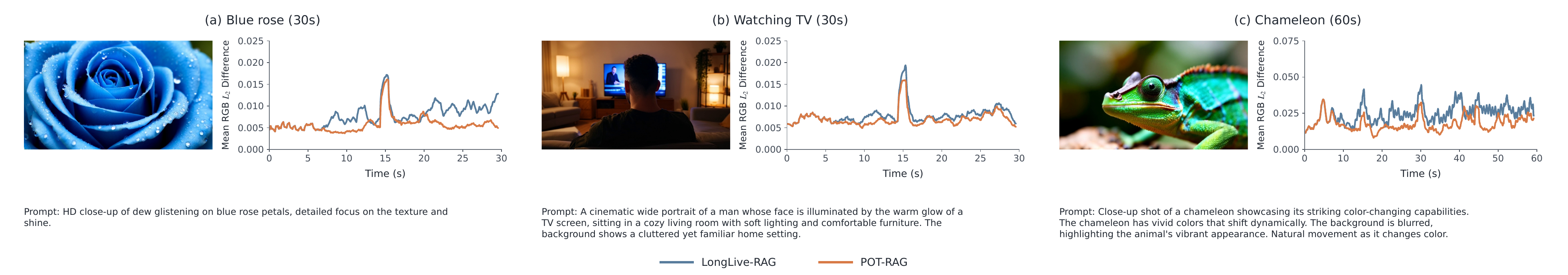}
\caption{Adjacent-frame RGB distances for two 30s examples and one 60s example.}
\label{fig:adjacent_frame_differences}
\end{figure*}

\begin{figure*}[!t]
\centering
\begin{minipage}[t]{0.6\textwidth}
    \vspace{0pt}
    \centering
    {\footnotesize (a) Segment-wise CLIP alignment\par}
    \vspace{2pt}
    \setlength{\tabcolsep}{3pt}
    \renewcommand{\arraystretch}{1.15}
    \resizebox{\linewidth}{!}{%
    \begin{tabular}{ccccccccc}
    \hline
    \multirow{2}{*}{Backbone}
    & \multirow{2}{*}{Method}
    & \multicolumn{6}{c}{Segment-wise CLIP Score $\uparrow$}
    & \multirow{2}{*}{Avg. $\uparrow$} \\
    & & 0--5s & 5--10s & 10--15s
    & 15--20s & 20--25s & 25--30s & \\
    \hline
    & LongLive-RAG
    & \textbf{33.47} & 32.91 & \textbf{32.76}
    & 32.53 & 32.35 & 32.23
    & 32.71 \\
    \rowcolor{oursbg}
    \cellcolor{white}
    \multirow{-2}{*}{LongLive}
    & \texttt{POT-RAG} (Ours)
    & 33.46 & \textbf{32.98} & 32.60
    & \textbf{32.65} & \textbf{32.71} & \textbf{32.53}
    & \textbf{32.82} \\
    \hline
    & LongLive-RAG
    & 32.85 & 32.30 & 31.98
    & \textbf{32.06} & 31.92 & 31.67
    & 32.13 \\
    \rowcolor{oursbg}
    \cellcolor{white}
    \multirow{-2}{*}{Self-Forcing}
    & \texttt{POT-RAG} (Ours)
    & \textbf{32.86} & \textbf{32.37} & \textbf{32.14}
    & 32.05 & \textbf{32.00} & \textbf{31.96}
    & \textbf{32.23} \\
    \hline
    & LongLive-RAG
    & \textbf{33.16} & \textbf{32.26} & 31.60
    & \textbf{31.68} & \textbf{31.57} & 31.38
    & 31.94 \\
    \rowcolor{oursbg}
    \cellcolor{white}
    \multirow{-2}{*}{Causal Forcing}
    & \texttt{POT-RAG} (Ours)
    & \textbf{33.16} & \textbf{32.26} & \textbf{31.73}
    & 31.67 & \textbf{31.57} & \textbf{31.45}
    & \textbf{31.97} \\
    \hline
    \end{tabular}%
    }
\end{minipage}
\hfill
\begin{minipage}[t]{0.35\textwidth}
    \vspace{0pt}
    \centering
    {\footnotesize (b) MLLM evaluation\par}
    \vspace{2pt}
    \includegraphics[width=\linewidth]{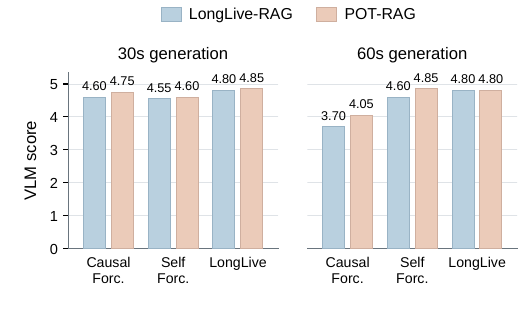}
\end{minipage}
\caption{Comparison of LongLive-RAG and \texttt{POT-RAG}.
(a) Segment-wise CLIP alignment for 30s video generation
on 128 MovieGenBench prompts per backbone.
Each video uses a fixed prompt.
Bold marks the higher score within each backbone pair,
with ties also highlighted.
Shaded rows denote \texttt{POT-RAG}.
(b) MLLM evaluation for 30s and 60s generation,
with a maximum score of 5.}
\label{fig:clip_vlm_comparison}
\end{figure*}

\subsection{Main Results}
\label{sec:main_results}

We first evaluate \texttt{POT-RAG} on VBench-Long across three autoregressive backbones and different generation lengths. Table~\ref{tab:vbench_long} reports the quantitative results for 30s and 60s. From the results, we observe three main findings.
\textbf{\textit{1)}} \texttt{POT-RAG} achieves competitive overall performance across different generation backbones and video lengths. For 30s generation, our method achieves the best average rank of 1.50, 1.83, and 1.75 on Self-Forcing, LongLive, and Causal-Forcing, respectively, outperforming LongLive-RAG by 0.67, 0.67, and 0.17 in average rank. For 60s generation, \texttt{POT-RAG} maintains the best average rank on LongLive and Causal-Forcing, achieving 1.92 and 1.50, respectively. These results demonstrate the effectiveness of constructing informative historical retrieval queries through progressive patch-level OT across different autoregressive generation frameworks.
\textbf{\textit{2)}} The advantages of \texttt{POT-RAG} are particularly evident in visual consistency and generation quality. At 30s, our method achieves the highest subject and background consistency across all three backbones. Moreover, \texttt{POT-RAG} achieves higher imaging quality than LongLive-RAG in 8 of 9 backbone-horizon settings (including all 60s and 120s runs). These improvements suggest that integrating fine-grained visual evidence across recent frames provides more informative retrieval queries for maintaining appearance and scene consistency during generation.
\textbf{\textit{3)}} The effectiveness of \texttt{POT-RAG} persists as the generation horizon extends. At 120s (Appendix Table~\ref{tab:supp_120s}), our method achieves the best average rank of 1.17 and 1.33 on LongLive and Causal-Forcing, respectively.

\begin{table*}[!t]
\centering
\footnotesize
\caption{Ablation results of query aggregation strategies on the LongLive backbone.
OT denotes optimal transport, Seq. denotes sequential
anchor updates, and $g_i$ denotes the temporal factor
applied to the semantic transport cost.
Bold and underline mark the best and second-best distinct values
within each column.
Shaded rows indicate \texttt{POT-RAG}.}
\label{tab:query_aggregation_ablation}
\resizebox{\textwidth}{!}{%
\begin{tabular}{llccc*{6}{c}c}
\toprule
\multirow{2}{*}{Backbone}
& \multirow{2}{*}{Method}
& \multicolumn{3}{c}{Components}
& \multicolumn{6}{c}{VBench Metrics}
& \multirow{2}{*}{Avg. Rank $\downarrow$} \\
\cmidrule(lr){3-5}
\cmidrule(lr){6-11}
& & OT & Seq. & $g_i$
& Subject Consist. $\uparrow$
& Background Consist. $\uparrow$
& Motion Smooth. $\uparrow$
& Dynamic Degree $\uparrow$
& Aesthetic Quality $\uparrow$
& Imaging Quality $\uparrow$
& \\
\midrule
\cellcolor{white}
& Baseline & -- & -- & --
& 97.53 & 96.39 & \textbf{98.77} & 44.84 & 59.24 & 68.42 & 4.83 \\

\cellcolor{white}
& Mean Pooling & -- & -- & --
& 97.61 & 96.50 & 98.61 & 50.61 & 59.22 & 68.61 & 4.83 \\

\cellcolor{white}
& Single-Pass OT & $\checkmark$ & -- & --
& \underline{97.68} & 96.54 & 98.66 & \underline{50.78} & \underline{59.31} & 68.94 & \underline{2.67} \\

\cellcolor{white}
& Sequential OT & $\checkmark$ & $\checkmark$ & --
& 97.64 & 96.52 & 98.64 & 50.43 & 59.26 & \underline{68.97} & 3.83 \\

\cellcolor{white}
& Temporal OT & $\checkmark$ & -- & $\checkmark$
& 97.66 & \underline{96.56} & \underline{98.69} & 50.55 & 59.19 & \textbf{69.02} & 3.00 \\

\rowcolor{oursbg}
\cellcolor{white}\multirow{-6}{*}{LongLive}
& \texttt{POT-RAG} & $\checkmark$ & $\checkmark$ & $\checkmark$
& \textbf{97.70} & \textbf{96.57} & 98.67 & \textbf{50.94} & \textbf{59.35} & 68.83 & \textbf{1.83} \\
\bottomrule
\end{tabular}%
}
\end{table*}

\noindent\textbf{Text-Video Alignment.}
We further evaluate text-video alignment using CLIP ViT-B/32~\cite{clip2021} by dividing each 30s video into six 5s intervals. As shown in Fig.~\ref{fig:clip_vlm_comparison}(a), \texttt{POT-RAG} consistently outperforms LongLive-RAG across all three backbones, improving the average CLIP scores from 32.71 to 32.82 on LongLive, 32.13 to 32.23 on Self-Forcing, and 31.94 to 31.97 on Causal-Forcing. Notably, the improvements remain evident in the final interval, suggesting that \texttt{POT-RAG} better preserves prompt-relevant visual information during extended generation. We also provide the adjacent-frame RGB distance in Fig.~\ref{fig:adjacent_frame_differences}. \texttt{POT-RAG} generally exhibits lower inter-frame RGB distances than LongLive-RAG, suggesting smoother transitions and better temporal consistency.

\begin{figure*}[!t]
\centering
\includegraphics[width=0.98\textwidth]{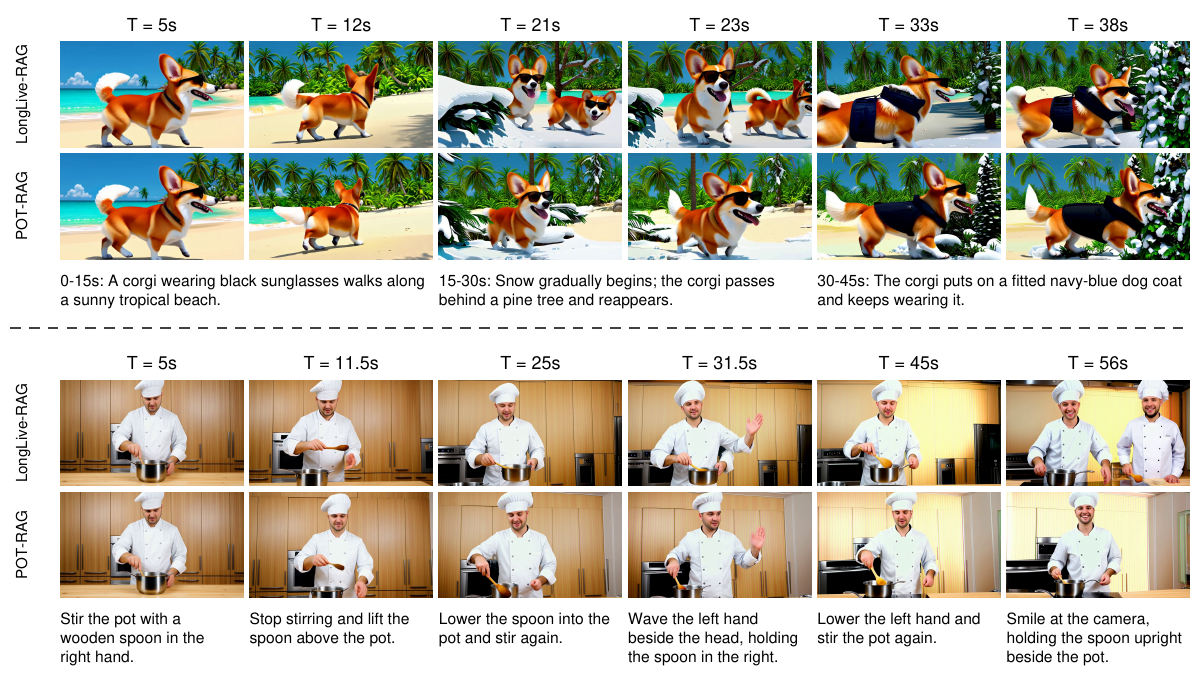}
\caption{Selected qualitative comparisons of LongLive-RAG and \texttt{POT-RAG}. Top: a 45s corgi sequence with three 15s prompts and two frames per prompt. Bottom: the 60s chef example with six prompts.}
\label{fig:qualitative_corgi_chef}
\end{figure*}

\noindent\textbf{MLLM Score.}
We additionally employ an MLLM-based evaluator to assess video exposure quality on a scale of 0--5 (Qwen3-VL-8B-Instruct is adopted here). As shown in Fig.~\ref{fig:clip_vlm_comparison}(b), \texttt{POT-RAG} outperforms LongLive-RAG in five of six settings and matches its performance in the remaining one. The improvements are particularly pronounced at 60s, increasing exposure scores from 3.70 to 4.05 on Causal-Forcing and from 4.60 to 4.85 on Self-Forcing. These results suggest that \texttt{POT-RAG} helps maintain stable visual exposure over longer generation horizons. Appendix Section~\ref{sec:supp_mllm} provides the evaluation protocol and judge prompt.

\noindent\textbf{Ablation Studies.}
We conduct ablation studies on LongLive to investigate the effects of various query aggregation strategies in Table~\ref{tab:query_aggregation_ablation} (with Self-Forcing and Causal-Forcing results in Appendix Table~\ref{tab:supp_aggregation}). Compared with mean pooling (4.83) and single-pass OT (2.67), the full \texttt{POT-RAG} achieves the best average rank of 1.83, demonstrating the effectiveness of combining sequential patch-level fusion with temporal cost scaling. We also report ablations on the temporal fusion window size $W$ in Appendix Table~\ref{tab:supp_window}, showing that a moderate fusion window provides a favorable balance across backbones.

\subsection{Qualitative Analysis}
\label{sec:qualitative}
We further compare \texttt{POT-RAG} with LongLive-RAG under dynamically changing text prompts. As illustrated in Fig.~\ref{fig:qualitative_corgi_chef}, \texttt{POT-RAG} better preserves subject identity and visual consistency across prompt transitions. In particular, our method maintains a single corgi throughout changes in scene conditions and clothing, whereas LongLive-RAG occasionally introduces duplicate subjects. Similarly, in the cooking scenario, \texttt{POT-RAG} maintains a consistent chef identity, while LongLive-RAG introduces an additional person in later frames. These examples suggest that our retrieval strategy helps preserve subject consistency during interactive long-video generation. Appendix
Figs.~\ref{fig:additional_qualitative_self_forcing}--\ref{fig:additional_qualitative_causal_forcing}
show additional 60s comparisons against the native backbones using fixed prompts.

\begin{figure}[!htbp]
    \centering
    \includegraphics[width=\columnwidth]{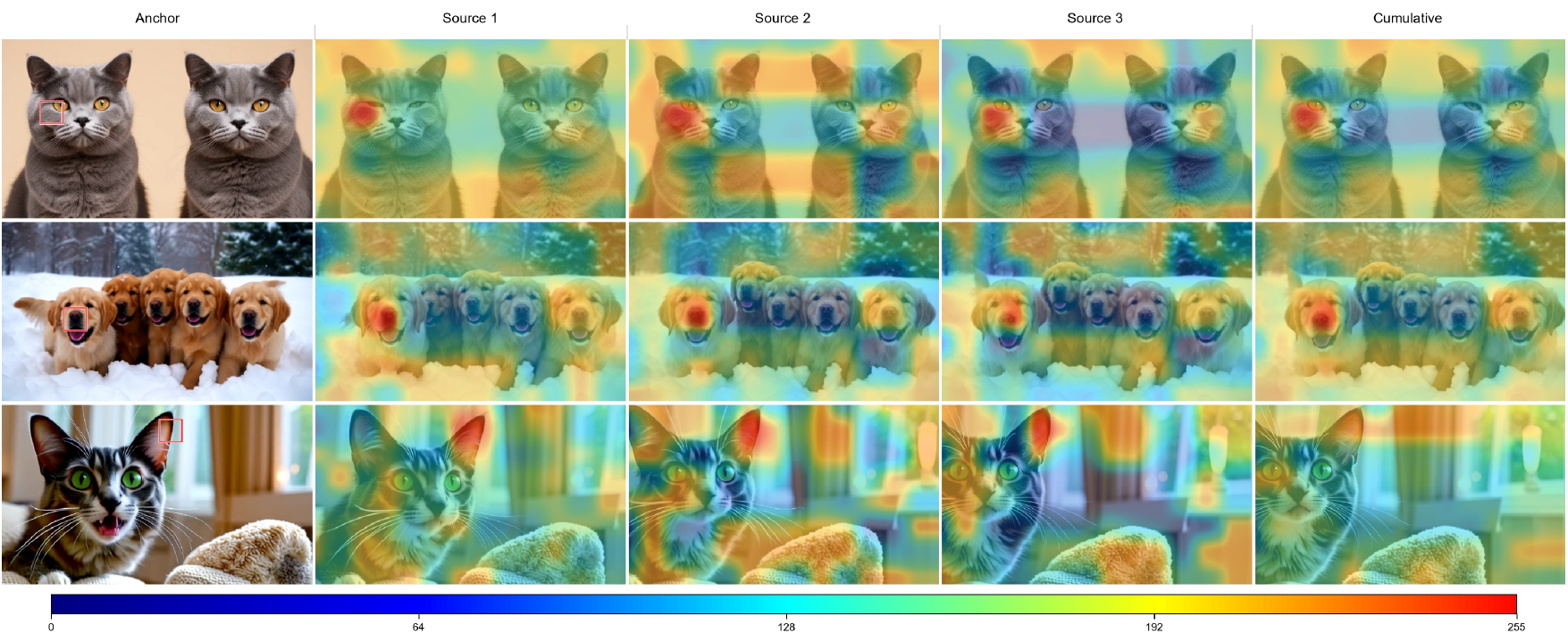}
    \caption{Progressive OT transport maps. \texttt{POT-RAG} successfully identifies semantically corresponding regions, capturing the evolving appearance of a cat's face, the corresponding noses of multiple dogs, and the spatial changes of a moving cat's ear.}
    \label{fig:spatial_ot_transport}
\end{figure}

\noindent\textbf{Visualization of Progressive OT Transport Maps.}
We further visualize the progressive OT transport maps to illustrate how local visual evidence is aggregated during virtual-frame construction. As shown in Fig.~\ref{fig:spatial_ot_transport}, the first column highlights the selected anchor region with a red box. Source~1--3 denote the transport maps obtained at three successive fusion steps, and Cumulative shows their accumulated transport responses at the same patch locations. Red indicates a high relative transport mass. These visualizations show that progressive OT consistently assigns higher transport mass to semantically related regions across frames, supporting the ability of \texttt{POT-RAG} to integrate fine-grained visual evidence over time.

%% file: sec/5_ablation.tex

%% file: sec/6_conclusion.tex
\section{Conclusion}
\label{sec:conclusion}

In this paper, we presented \texttt{POT-RAG}, a training-free retrieval framework for long-horizon video generation that constructs informative historical retrieval queries through progressive patch-level optimal transport. By establishing temporally modulated patch correspondences forward across recent frames, \texttt{POT-RAG} partitions source patches into load-normalized virtual-frame updates and directly preserved residual tokens, combining them with the initial spatial anchor into a unified query representation without additional retriever training. Extensive experiments across three autoregressive video generation backbones and generation lengths up to 120s demonstrate the effectiveness of \texttt{POT-RAG}, achieving the best average VBench-Long rank in most evaluated settings. Further ablation studies and qualitative analyses validate the contributions of progressive OT fusion and illustrate its ability to preserve visual consistency during long-horizon and interactive video generation.

%% file: sec/X_suppl.tex
\clearpage
\appendix
\makeatletter
\setlength{\@fptop}{0pt}
\setlength{\@dblfptop}{0pt}
\setlength{\@fpsep}{12pt}
\setlength{\@dblfpsep}{12pt}
\makeatother
\setcounter{section}{0}
\renewcommand{\thesection}{\Alph{section}}
\setcounter{table}{0}
\setcounter{figure}{0}
\setcounter{equation}{0}
\renewcommand{\thetable}{S\arabic{table}}
\renewcommand{\thefigure}{S\arabic{figure}}
\renewcommand{\theequation}{S\arabic{equation}}
\ifdefined\theHtable\renewcommand{\theHtable}{supp.\arabic{table}}\fi
\ifdefined\theHfigure\renewcommand{\theHfigure}{supp.\arabic{figure}}\fi
\ifdefined\theHequation\renewcommand{\theHequation}{supp.\arabic{equation}}\fi

\section{Experimental Settings}
\label{sec:supp_setup}

\noindent\textbf{Implementation details.}\quad
We implement \texttt{POT-RAG} on the LongLive, Self-Forcing,
and Causal-Forcing backbones from Sec.~\ref{sec:exp_setup},
using the pretrained retrieval autoencoder (AE) and linear projector from LongLive-RAG.
The same retrieval weights are shared across all three backbones.
Both the retrieval modules and the video generators remain
frozen, and no additional training is required.

Following Sec.~\ref{sec:virtual_frame} and Fig.~\ref{fig:pot_rag_framework},
we construct a retrieval query from the $W$ most recent completed latent frames. The frozen AE encoder maps each latent
frame to a pre-pooling spatial feature map ($N=104$ spatial patches
of dimension $d=256$ for $832\times480$ generation).
Taking the earliest frame in the window as the initial spatial
anchor $P_1$, we progressively align and fuse subsequent frames in
chronological order via entropy-regularized OT (Eq.~\eqref{eq:progressive_ot})
with the temporally scaled cost in Eq.~\eqref{eq:temporal_cost}. At each step, source
patches whose peak row-normalized transport probability falls below
the $\rho$-quantile ($\rho=0.3$) are preserved directly as residual
tokens $\mathcal{R}^{(i)}$, while the remaining strongly matched
source patches update the evolving virtual frame via load-normalized
aggregation. After $W-1$ steps, we concatenate the initial anchor
$P_1$, the retained residual tokens $\{\mathcal{R}^{(i)}\}_{i=1}^{W-1}$,
and the updated virtual frame $Q^{(W-1)}$ along the token dimension,
apply mean pooling across all tokens, and pass the result through the
frozen AE linear projection followed by $\ell_2$ normalization to
obtain the query $q_t$. If fewer than $W$ completed latent frames are
available, we fall back to the latest completed latent frame alone,
following LongLive-RAG.

The query ranks eligible evicted frames by cosine similarity
(Eq.~\eqref{eq:rag_retrieval}), excluding the $K_e=5$ most recently evicted frames adjacent to the active
local window (matching LongLive-RAG's recency-guard policy). We select
the six highest-scoring candidates (or all eligible candidates if fewer
than six are available) and inject their cached historical key-value (KV)
representations with online rotary position embeddings alongside one sink
frame and five recent frames. If no historical candidates are available,
generation uses only the sink and recent frames. Thus, $W$ specifies the
number of recent latent frames used to construct the retrieval query,
while the generator's maximum attention budget remains fixed at 12 frames.
Table~\ref{tab:supp_config} summarizes the default settings.

\begin{table}[!htbp]
\centering
\caption{Default inference and query-construction settings.}
\label{tab:supp_config}
\footnotesize
\setlength{\tabcolsep}{4pt}
\renewcommand{\arraystretch}{1.1}
\begin{tabularx}{\columnwidth}{lX}
\hline
Setting & Value \\
\hline
Evaluation prompts
& 128 MovieGenBench prompts \\
Fusion window $W$
& 4 completed latent frames \\
Anchor frame
& Earliest frame in the recent window ($P_1$) \\
Historical retrieval
& Top-6 cosine similarity (cached historical KV) \\
Recency guard $K_e$
& 5 most recently evicted latent frames \\
Context allocation
& 1 sink, 6 historical, 5 recent frames \\
Entropy regularization $\varepsilon$
& 0.1 \\
Maximum Sinkhorn iterations
& 100 (early-stop threshold $10^{-2}$) \\
Residual-patch keep ratio $\rho$
& 0.3 (quantile on source peak transport prob.) \\
Fusion scale $\lambda$
& 1.0 \\
Temporal scale $\sigma$
& 1.5 latent-frame units \\
OT precision
& FP32 \\
Frame rate
& 16 fps \\
Output resolution
& $832\times480$ \\
Frames per AR block
& 3 latent frames \\
Denoising steps
& 4: 1000, 750, 500, 250 \\
\hline
\end{tabularx}
\end{table}

\medskip
\noindent\textbf{Evaluation protocol.}\quad
For each backbone, we evaluate 30s, 60s, and 120s generations
on 128 MovieGenBench prompts using the official VBench-Long
scripts and report the six metrics used in the main paper.
Each video is generated with a single fixed prompt.
Avg.~Rank is the mean of the ranks across these six metrics
(with average-tie handling on the reported scores),
computed separately for each backbone and comparison set.
It summarizes relative performance within that set;
ranks from different sets are not directly comparable
and do not establish statistical significance.

For the 30s CLIP evaluation in Fig.~\ref{fig:clip_vlm_comparison}(a), we uniformly
sample frames at 2 fps and evaluate six consecutive 5s intervals
using CLIP ViT-B/32.
Each sampled frame is compared with the video's generation
prompt using the cosine similarity between L2-normalized
image and text embeddings, scaled by 100.
We first average the frame scores within each interval,
then average the six interval scores to obtain a video-level
score. The final score is the mean over the evaluated prompts.

\begin{table*}[!t]
\centering
\caption{VBench-Long comparison for 120s generation on 128 prompts. Metric scores for all non-\texttt{POT-RAG} methods are taken from LongLive-RAG. Ranks refer to the five listed methods within each backbone. Bold and underline mark the best and second-best distinct values within each backbone.}
\label{tab:supp_120s}
\footnotesize
\setlength{\tabcolsep}{2.5pt}
\renewcommand{\arraystretch}{1.12}
\begin{tabularx}{\textwidth}{l*{7}{>{\centering\arraybackslash}X}}
\hline
Method & Subject & Background & Motion & Dynamic & Aesthetic & Imaging & Avg. \\
& Consist. $\uparrow$ & Consist. $\uparrow$ & Smooth. $\uparrow$ & Degree $\uparrow$ & Quality $\uparrow$ & Quality $\uparrow$ & Rank $\downarrow$ \\
\hline
Self-Forcing
& 96.12 & 95.32 & 98.27 & 43.39 & 55.64 & 61.57 & 4.17 \\

+ $\infty$-RoPE
& 97.15 & 96.09 & 98.55 & \textbf{46.29} & 55.11 & 61.81 & 3.17 \\

+ Deep Forcing
& 96.92 & \textbf{96.83} & \textbf{98.97} & 15.23 & 52.84 & 57.93 & 3.50 \\

+ LongLive-RAG
& \textbf{97.64} & 96.40 & \underline{98.75} & \underline{44.10} & \underline{56.30} & \underline{64.16} & \textbf{2.00} \\

\rowcolor{oursbg}

+ \texttt{POT-RAG} (Ours)
& \underline{97.58} & \underline{96.48} & 98.72 & 43.01 & \textbf{56.66} & \textbf{65.74} & \underline{2.17} \\
\hline
LongLive
& 96.93 & 95.64 & 98.58 & 47.12 & \underline{57.90} & \underline{66.95} & 3.42 \\

+ $\infty$-RoPE
& 96.81 & 95.65 & 98.48 & \textbf{53.59} & 56.73 & 66.19 & 4.00 \\

+ Deep Forcing
& 97.17 & 95.72 & 98.57 & 46.03 & 56.98 & 66.03 & 4.00 \\

+ LongLive-RAG
& \underline{97.22} & \underline{95.88} & \underline{98.62} & 50.25 & 57.57 & \underline{66.95} & \underline{2.42} \\

\rowcolor{oursbg}

+ \texttt{POT-RAG} (Ours)
& \textbf{97.43} & \textbf{96.36} & \textbf{98.63} & \underline{51.56} & \textbf{57.92} & \textbf{68.26} & \textbf{1.17} \\
\hline
Causal-Forcing
& 92.98 & \underline{94.66} & 95.41 & 63.79 & 47.31 & 58.23 & 4.33 \\

+ $\infty$-RoPE
& 93.45 & 93.56 & 95.95 & \textbf{93.44} & 53.47 & 66.81 & 3.00 \\

+ Deep Forcing
& 93.19 & 94.04 & 95.60 & 76.45 & 46.86 & 61.58 & 4.17 \\

+ LongLive-RAG
& \underline{94.38} & 94.08 & \underline{96.56} & \underline{90.21} & \underline{54.82} & \underline{68.23} & \underline{2.17} \\

\rowcolor{oursbg}

+ \texttt{POT-RAG} (Ours)
& \textbf{95.95} & \textbf{95.50} & \textbf{97.31} & 79.24 & \textbf{56.38} & \textbf{69.99} & \textbf{1.33} \\
\hline
\end{tabularx}
\end{table*}

\section{120s Generation Results}
\label{sec:supp_120s}

We extend the 30s and 60s evaluation in Table~\ref{tab:vbench_long}
to 120s to test whether the benefits of query fusion persist.
The attention budget remains fixed at 12 frames, while the
pool of generated history continues to grow.
As shown in Table~\ref{tab:supp_120s}, \texttt{POT-RAG} achieves the
best average ranks on LongLive and Causal-Forcing,
with scores of 1.17 and 1.33, respectively.
Across all three backbones, it obtains the highest Aesthetic
Quality and Imaging Quality scores among the reported methods.
On Self-Forcing, \texttt{POT-RAG} ranks second overall with an average
rank of 2.17, compared with 2.00 for LongLive-RAG.
These results suggest that the visual-quality benefits extend
to longer generation horizons, while improvements in consistency
and motion-related metrics remain backbone-dependent.

\begin{table*}[!t]
\centering
\caption{Ablation study on the \texttt{POT-RAG} window size $W$ for 30s video generation on 128 MovieGenBench prompts. The AE, Top-6 cosine retrieval, and total attention budget of 12 frames are kept fixed. $W=4$ denotes the default configuration. Bold and underline mark the best and second-best distinct values within each backbone. Avg.~Rank is computed over the six metrics using all five window settings.}
\label{tab:supp_window}
\footnotesize
\setlength{\tabcolsep}{2.5pt}
\renewcommand{\arraystretch}{1.12}
\begin{tabularx}{\textwidth}{ll*{7}{>{\centering\arraybackslash}X}}
\hline
Backbone & $W$ & Subject & Background & Motion & Dynamic & Aesthetic & Imaging & Avg. \\
& & Consist. $\uparrow$ & Consist. $\uparrow$ & Smooth. $\uparrow$ & Degree $\uparrow$ & Quality $\uparrow$ & Quality $\uparrow$ & Rank $\downarrow$ \\
\hline
\cellcolor{white}
& 2
& \underline{97.66} & 96.55 & \textbf{98.67} & \underline{50.31} & \underline{59.26} & 68.88 & 2.92 \\

\cellcolor{white}
& 3
& \underline{97.66} & \textbf{96.59} & \textbf{98.67} & 50.26 & 59.24 & \textbf{69.14} & \underline{2.42} \\

\rowcolor{oursbg}
\cellcolor{white}
& 4
& \textbf{97.70} & 96.57 & \textbf{98.67} & \textbf{50.94} & \textbf{59.35} & 68.83 & \textbf{2.25} \\

\cellcolor{white}
& 5
& \underline{97.66} & \underline{96.58} & \underline{98.66} & 50.05 & 59.25 & 68.92 & 3.33 \\

\cellcolor{white}
\multirow{-5}{*}{LongLive}
& 6
& 97.65 & 96.54 & \textbf{98.67} & 50.00 & 59.22 & \underline{68.94} & 4.08 \\
\hline
\cellcolor{white}
& 2
& 97.81 & 96.72 & \textbf{98.68} & \textbf{45.73} & 57.37 & 66.59 & 3.50 \\

\cellcolor{white}
& 3
& \underline{97.84} & \textbf{96.75} & \underline{98.67} & \underline{45.68} & 57.56 & 66.69 & \underline{2.50} \\

\rowcolor{oursbg}
\cellcolor{white}
& 4
& 97.83 & 96.72 & 98.65 & 45.37 & \textbf{57.65} & 66.70 & 3.42 \\

\cellcolor{white}
& 5
& 97.81 & \underline{96.73} & 98.64 & 45.42 & 57.50 & \underline{66.88} & 3.75 \\

\cellcolor{white}
\multirow{-5}{*}{Self-Forcing}
& 6
& \textbf{97.86} & \textbf{96.75} & \underline{98.67} & 45.47 & \underline{57.63} & \textbf{66.99} & \textbf{1.83} \\
\hline
\cellcolor{white}
& 2
& \underline{95.99} & \underline{95.55} & 97.29 & 81.20 & 56.96 & 69.37 & 3.50 \\

\cellcolor{white}
& 3
& \textbf{96.03} & \textbf{95.57} & 97.28 & \underline{81.25} & \textbf{57.48} & \textbf{69.80} & \textbf{1.83} \\

\rowcolor{oursbg}
\cellcolor{white}
& 4
& \underline{95.99} & \underline{95.55} & \textbf{97.34} & \textbf{81.30} & 57.31 & 69.34 & \underline{2.50} \\

\cellcolor{white}
& 5
& 95.97 & 95.54 & \underline{97.33} & 80.52 & \underline{57.37} & \underline{69.59} & 3.00 \\

\cellcolor{white}
\multirow{-5}{*}{Causal-Forcing}
& 6
& 95.93 & 95.52 & 97.31 & 79.90 & 57.30 & 69.53 & 4.17 \\
\hline
\end{tabularx}
\end{table*}

\section{Additional Ablation Results}
\label{sec:supp_ablations}

\subsection{Temporal Fusion Window}
We vary $W\in\{2,3,4,5,6\}$ while keeping the AE,
Top-6 retrieval, and 12-frame attention budget fixed.
Table~\ref{tab:supp_window} reports the results for
all three backbones.
The best average rank is achieved with $W=4$ on LongLive
(2.25), $W=6$ on Self-Forcing (1.83), and $W=3$ on
Causal-Forcing (1.83).
These results show that the preferred fusion window
depends on the backbone.
We retain $W=4$ as a shared default across the experiments,
rather than selecting a separate optimum for each backbone.

\begin{table*}[!t]
\centering
\caption{Comparison of query aggregation strategies on Self-Forcing and Causal-Forcing. Baseline denotes LongLive-RAG. Table~\ref{tab:query_aggregation_ablation} reports the LongLive results. OT denotes optimal transport, Seq. denotes sequential anchor updates, and $g_i$ denotes the temporal factor applied to the semantic transport cost. Bold and underline mark the best and second-best distinct values within each backbone. Shaded rows indicate \texttt{POT-RAG}.}
\label{tab:supp_aggregation}
\footnotesize
\setlength{\tabcolsep}{2.5pt}
\renewcommand{\arraystretch}{1.12}
\begin{tabularx}{\textwidth}{llccc*{7}{>{\centering\arraybackslash}X}}
\hline
& & \multicolumn{3}{c}{Components} & \multicolumn{6}{c}{VBench Metrics} & \\
Backbone & Method & OT & Seq. & $g_i$ & Subject & Background & Motion & Dynamic & Aesthetic & Imaging & Avg. \\
& & & & & Consist. $\uparrow$ & Consist. $\uparrow$ & Smooth. $\uparrow$ & Degree $\uparrow$ & Quality $\uparrow$ & Quality $\uparrow$ & Rank $\downarrow$ \\
\hline
\cellcolor{white}
& Baseline & -- & -- & --
& 97.57 & 96.56 & \textbf{98.76} & 42.24 & 57.17 & 65.43 & 5.17 \\

\cellcolor{white}
& Mean Pooling & -- & -- & --
& 97.69 & 96.63 & 98.58 & 46.12 & 57.49 & 66.55 & 4.00 \\

\cellcolor{white}
& Single-Pass OT & $\checkmark$ & -- & --
& 97.62 & 96.59 & 98.55 & 45.78 & 57.38 & 66.48 & 5.00 \\

\cellcolor{white}
& Sequential OT & $\checkmark$ & $\checkmark$ & --
& 97.76 & 96.67 & 98.61 & \underline{46.54} & 57.56 & 66.62 & 3.00 \\

\cellcolor{white}
& Temporal OT & $\checkmark$ & -- & $\checkmark$
& \underline{97.81} & \underline{96.70} & 98.63 & \textbf{46.91} & \underline{57.61} & \underline{66.67} & \underline{2.00} \\

\rowcolor{oursbg}
\cellcolor{white}\multirow{-6}{*}{Self-Forcing}
& \texttt{POT-RAG} & $\checkmark$ & $\checkmark$ & $\checkmark$
& \textbf{97.83} & \textbf{96.72} & \underline{98.65} & 45.37 & \textbf{57.65} & \textbf{66.70} & \textbf{1.83} \\
\hline
\cellcolor{white}
& Baseline & -- & -- & --
& 95.43 & 94.79 & 97.16 & \textbf{82.29} & 57.31 & \textbf{70.07} & 3.92 \\

\cellcolor{white}
& Mean Pooling & -- & -- & --
& 95.96 & 95.51 & 97.21 & 80.81 & 57.23 & \underline{69.61} & 4.17 \\

\cellcolor{white}
& Single-Pass OT & $\checkmark$ & -- & --
& 95.91 & 95.49 & 97.27 & 80.87 & 57.28 & 69.53 & 4.17 \\

\cellcolor{white}
& Sequential OT & $\checkmark$ & $\checkmark$ & --
& \underline{95.98} & \underline{95.54} & \underline{97.31} & 80.65 & \underline{57.38} & 69.46 & 3.17 \\

\cellcolor{white}
& Temporal OT & $\checkmark$ & -- & $\checkmark$
& 95.94 & 95.52 & 97.25 & \underline{81.43} & \textbf{57.51} & 69.49 & \underline{3.00} \\

\rowcolor{oursbg}
\cellcolor{white}\multirow{-6}{*}{Causal-Forcing}
& \texttt{POT-RAG} & $\checkmark$ & $\checkmark$ & $\checkmark$
& \textbf{95.99} & \textbf{95.55} & \textbf{97.34} & 81.30 & 57.31 & 69.34 & \textbf{2.58} \\
\hline
\end{tabularx}
\end{table*}

\subsection{Query Aggregation}

Table~\ref{tab:supp_aggregation} provides the additional Self-Forcing
and Causal-Forcing results. Baseline denotes LongLive-RAG, which
uses the latest completed latent as its retrieval query.
All aggregation variants use $W=4$ and the same frozen encoder,
retrieval budget, and generation settings. Mean Pooling uses no OT.
Single-Pass OT uses OT without sequential anchor updates or the
temporal factor; Sequential OT adds anchor updates, while Temporal
OT adds the temporal factor without sequential updates. \texttt{POT-RAG}
uses both.

\section{MLLM Exposure Evaluation Protocol}
\label{sec:supp_mllm}

For the exposure scores in Fig.~\ref{fig:clip_vlm_comparison}(b), we assess
LongLive-RAG and \texttt{POT-RAG} with Qwen3-VL-8B-Instruct
using the exposure rubric from LongLive-RAG.
The judge receives each complete video through its native video
input, using all decoded frames in chronological order.
Frame subsampling is disabled, and no additional cap is imposed
on the number of input frames.
We use bfloat16 weights, deterministic decoding
(\texttt{do\_sample=False}), and at most 1,024 generated tokens.
Each video receives one integer score from 0 to 5;
the reported score for each method is the mean over its
evaluated videos.
Method names, paths, competing results, and generation prompts
are not included in the judge input.
The model-based ratings supplement the benchmark metrics
and are not treated as human-preference estimates.

The shaded panel provides the complete evaluation prompt.

\begin{tcolorbox}[
    enhanced,
    breakable,
    colback=black!2,
    colframe=black!45,
    colbacktitle=black!10,
    coltitle=black,
    fonttitle=\bfseries\footnotesize,
    fontupper={\footnotesize
        \setlength{\smallskipamount}{1.5pt}
        \setlength{\medskipamount}{3pt}},
    title={Prompt for VLM Exposure Evaluation},
    boxrule=0.5pt,
    arc=1pt,
    left=6pt,
    right=6pt,
    top=5pt,
    bottom=5pt,
    before skip=5pt,
    after skip=5pt
]

You are an expert video quality assessor. Your task is
to evaluate the ``Overall Exposure Quality'' of the
provided video file.

Since exposure can change over time, you must watch
the entire video and provide a single aggregate score
based on the severity and duration of any exposure issues.

\medskip
\noindent\textbf{Scoring Scale}

\smallskip
\noindent\textbf{0: Catastrophic.}
The video is dominated by pure white (blown out)
or pure black (crushed) frames for a significant
duration, rendering the content largely unreadable.

\smallskip
\noindent\textbf{1: Severe.}
Large portions of the video suffer from severe
over- or under-exposure, substantially impairing
visibility and ruining the viewer's experience.

\smallskip
\noindent\textbf{2: Noticeable.}
Persistent clipping in highlights or shadows
throughout the video, or frequent noticeable
shifts that cause a significant loss of detail.

\smallskip
\noindent\textbf{3: Moderate.}
Exposure is generally acceptable, but contains
brief periods of over/under-exposure, or constant
but minor highlight/shadow clipping that preserves
core visual information.

\smallskip
\noindent\textbf{4: Minor.}
Exposure is mostly excellent. Small regions are
occasionally too bright or dark, or there is a
very brief, negligible fluctuation, but it does
not disrupt visibility.

\smallskip
\noindent\textbf{5: Perfect.}
Rock-solid, well-balanced lighting across the
entire frame and duration. No distracting
over-exposure, darkening, or unnatural shifts.

\medskip
\noindent\textbf{Evaluation Guidelines}

\smallskip
If the video has mixed quality (e.g., mostly a ``5''
but has a 2-second period of ``1''), penalize the
overall score based on how distracting that bad
period is (e.g., an overall score of 2 or 3).

Pay attention to both the spatial extent (how much
of the screen is affected) and the temporal extent
(how long the issue lasts).

\medskip
\noindent\textbf{Output Format}

\smallskip
First, provide a brief analysis summarizing the
exposure across the video's duration (mentioning
any specific moments of over/under-exposure if
they exist). Then, output the final integer score
wrapped in
\texttt{\textless score\textgreater\textless/score\textgreater}
tags.

\medskip
\noindent\textbf{Example:}

\smallskip
\noindent\textit{Analysis:}
The first 5 seconds are perfectly exposed,
but when the camera pans to the window, the sky
becomes completely blown out for the remainder
of the video, losing all highlight detail.

\smallskip
\noindent\textit{Score:}
\texttt{\textless score\textgreater3\textless/score\textgreater}

\end{tcolorbox}

\onecolumn
\section{Additional Qualitative Results}
\label{sec:supp_additional_qualitative}

\begin{figure}[!htbp]
\centering
\includegraphics[width=\textwidth]{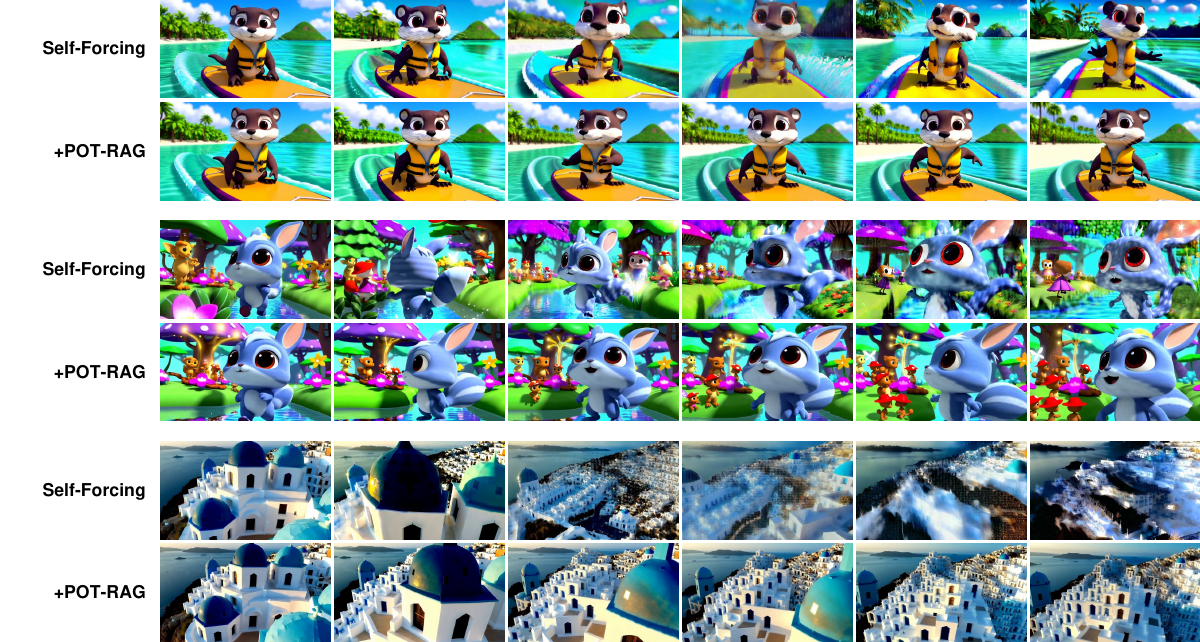}
\caption[Additional qualitative comparisons with Self-Forcing.]{%
\textbf{Additional qualitative comparisons with Self-Forcing.}
Each of the top, middle, and bottom pairs compares the native
backbone (upper row) with +\texttt{POT-RAG} (lower row). Columns show
5, 15, 25, 35, 45, and 55 seconds of a 60s generation.
The complete prompt and visual analysis for each pair follow.
\par\smallskip
\textbf{Top pair.} \textbf{Prompt}:\textit{
``An adorable happy otter confidently stands on a surfboard wearing a yellow lifejacket, riding along turquoise tropical waters near lush tropical islands. The otter has a playful expression, its fur glistening in the sunlight. The 3D digital render art style highlights the vibrant colors and detailed textures of the ocean and islands. Wide shot, dynamic movement.''}
\textbf{Analysis:}
At 35s, the native result develops streaking across the otter and surfboard, while the face becomes elongated relative to the early frames. \texttt{POT-RAG} preserves a more consistent facial outline and yellow lifejacket, with a clear turquoise sea and tropical shoreline in the displayed frames.
\par\smallskip
\textbf{Middle pair.} \textbf{Prompt:}
\textit{``3D animation of a small, round, fluffy creature with big, expressive eyes exploring a vibrant, enchanted forest. The creature, a whimsical blend of a rabbit and a squirrel, has soft blue fur and a bushy, striped tail. It hops along a sparkling stream, its eyes wide with wonder. The forest is alive with magical elements: flowers that glow and change colors, trees with leaves in shades of purple and silver, and small floating lights that resemble fireflies. The creature stops to playfully interact with a group of tiny, fairy-like beings dancing around a mushroom ring. It then looks up in awe at a large, glowing tree that seems to be the heart of the forest. Medium shot, dynamic camera movement following the creature.''}
\textbf{Analysis:}
In the native result, the initially smooth blue face becomes mottled over 35--55s, and the eye rims become more pronounced and irregular. \texttt{POT-RAG} retains a more consistent blue facial surface and clearer eye boundaries as the character turns, while the stream, plants, and colorful forest elements remain recognizable.
\par\smallskip
\textbf{Bottom pair.} \textbf{Prompt:}
\textit{``Aerial view of Santorini during the blue hour, showcasing the stunning architecture of white Cycladic buildings with blue domes. The caldera views are breathtaking, and the lighting creates a beautiful, serene atmosphere with soft, warm hues. Camera slowly descends, capturing the intricate details of the buildings and the vast, tranquil sea below. Medium shot.''}
\textbf{Analysis:}
At 25s, the native buildings begin to develop mottled textures. Over 35--55s, these artifacts spread into strong streaking, and the boundaries between the white walls, roofs, and sea become less distinct. \texttt{POT-RAG} retains clearer building edges and window openings, together with the white-wall and blue-dome palette and a recognizable coastline as the viewpoint changes.
}

\label{fig:additional_qualitative_self_forcing}
\end{figure}

\begin{figure}[!htbp]
\centering
\includegraphics[width=\textwidth]{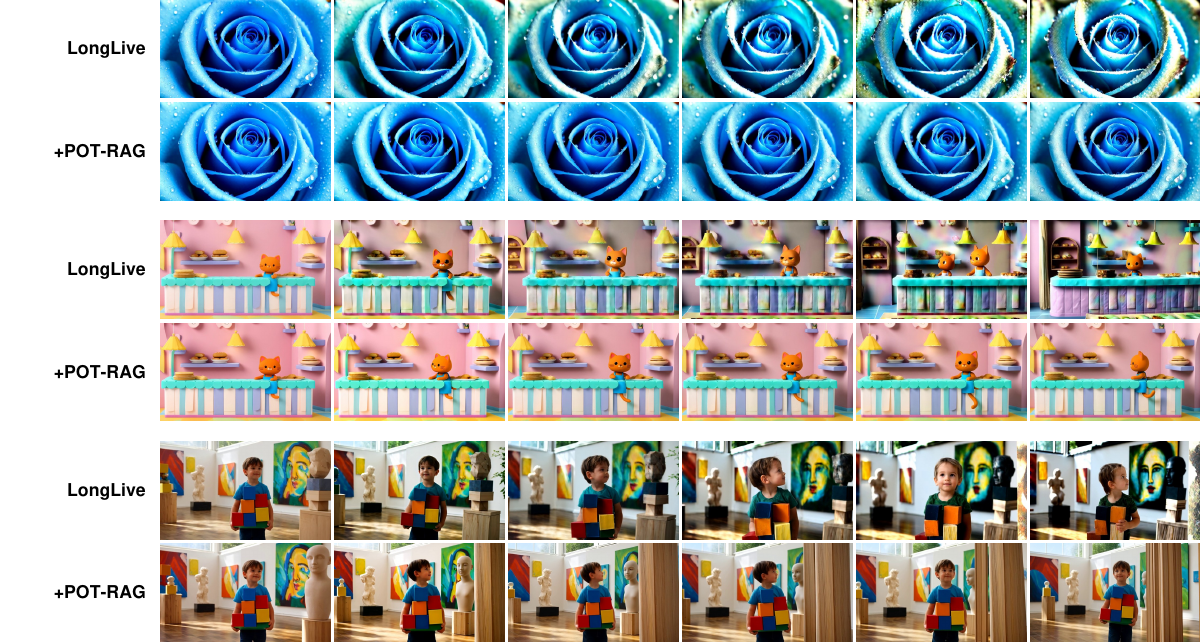}
\caption[Additional qualitative comparisons with LongLive.]{%
\textbf{Additional qualitative comparisons with LongLive.}
Each of the top, middle, and bottom pairs compares the native
backbone (upper row) with +\texttt{POT-RAG} (lower row). Columns show
5, 15, 25, 35, 45, and 55 seconds of a 60s generation.
The complete prompt and visual analysis for each pair follow.
\par\smallskip
\textbf{Top pair.} \textbf{Prompt:}
\textit{``HD close-up of dew glistening on blue rose petals, detailed focus on the texture and shine.''}
\textbf{Analysis:}
The native result progressively develops greenish-brown tints on the outer petals and coarse bright rims, particularly at 45--55s. \texttt{POT-RAG} keeps the petals closer to their initial blue appearance, with smoother petal surfaces and distinct dew highlights.
\par\smallskip
\textbf{Middle pair.} \textbf{Prompt:}
\textit{``A charming handcrafted paper-and-clay bakery interior, with pastel pink walls, turquoise counter tiles, lilac shelves and warm yellow lamps. One small orange cat wearing a blue apron stands behind the counter beside trays of bread. The camera slowly tracks across the colorful room as the cat gently turns its head. Preserve the same cozy bakery, folded-paper details and clean pastel palette throughout. A continuous medium-wide shot, soft balanced lighting, polished
stop-motion style.''}
\textbf{Analysis:}
This example shows a clear change in background color. Over 25--55s, the native pink wall acquires gray-green casts, and the counter develops multicolored blotches. A second orange cat also appears at 45s, despite the prompt specifying one cat. \texttt{POT-RAG} preserves the pink walls, turquoise counter edge, and pastel shelving, while maintaining a single visible cat across the displayed frames.
\par\smallskip
\textbf{Bottom pair.} \textbf{Prompt:}
\textit{``A little man carrying blocks, walking through an art gallery with a curious expression. The gallery is filled with modern paintings and sculptures, and the blocks he carries are colorful and varied. He pauses in front of a large abstract painting, contemplating it thoughtfully. Natural lighting highlights his joyful demeanor. Medium shot, slightly overhead view.''}
\textbf{Analysis:}
Over 35--55s, the native character's blue shirt shifts toward green, and some carried blocks acquire more muted, wood-like colors and textures. The wall portrait also changes in color and facial appearance: its initially yellow-and-blue face becomes darker and green-tinted, with altered facial contours in the later frames. \texttt{POT-RAG} more consistently retains the blue shirt and the saturated colors of the carried blocks, while the visible gallery background maintains a more consistent color palette as the view changes.
}
\label{fig:additional_qualitative_longlive}
\end{figure}

\begin{figure}[!htbp]
\centering
\includegraphics[width=\textwidth]{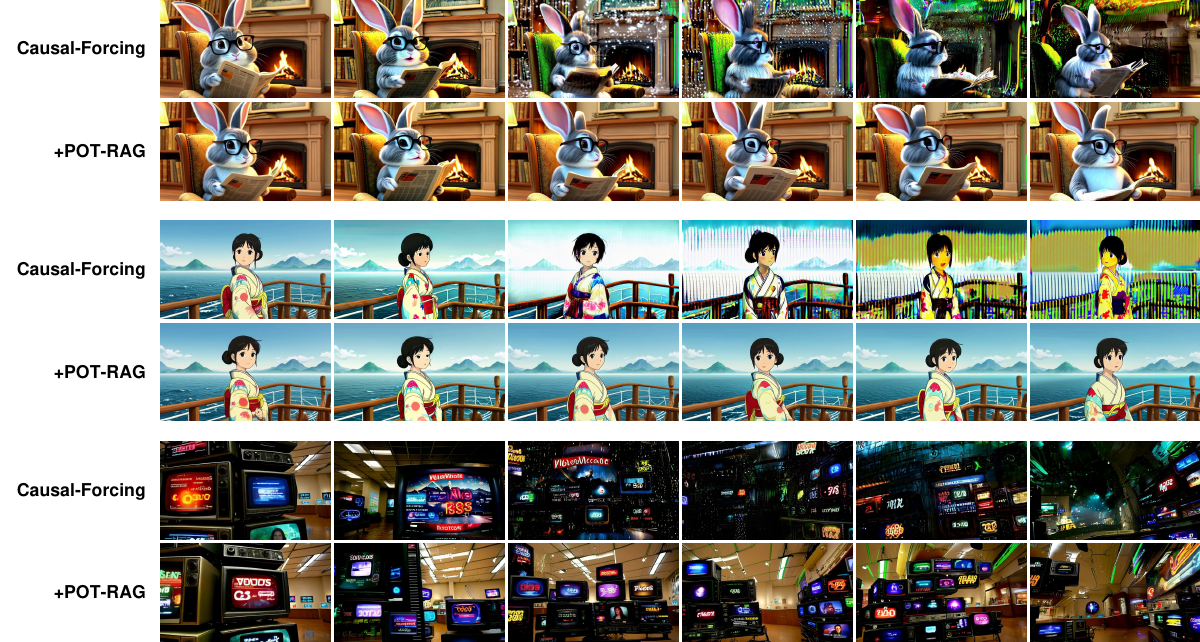}
\caption[Additional qualitative comparisons with Causal-Forcing.]{%
\textbf{Additional qualitative comparisons with Causal-Forcing.}
Each of the top, middle, and bottom pairs compares the native
backbone (upper row) with +\texttt{POT-RAG} (lower row). Columns show
5, 15, 25, 35, 45, and 55 seconds of a 60s generation.
The complete prompt and visual analysis for each pair follow.
\par\smallskip
\textbf{Top pair.} \textbf{Prompt:}
\textit{``A cute rabbit wearing glasses sits on a chair, reading a newspaper. The rabbit has soft fur, big round eyes, and a small nose. It is sitting upright with its paws on its lap. The background shows a cozy living room with a fireplace and bookshelves. Soft lighting and warm colors. Close-up view, gentle reading motion.''}
\textbf{Analysis:}
The native result begins to show bright speckles around the fireplace at 25s, followed by strong green-yellow color artifacts across the chair, bookshelves, and rabbit in later frames. \texttt{POT-RAG} retains the warm brown room palette and clearer outlines of the rabbit, glasses, newspaper, and fireplace over the same displayed timestamps.
\par\smallskip
\textbf{Middle pair.} \textbf{Prompt:}
\textit{``Japanese animated film, a young woman stands on a ship, looking back at the camera with a thoughtful expression. She wears a traditional kimono with colorful patterns, her hair tied in a neat bun. The background shows waves and distant mountains, with a blurred horizon. Medium shot, slightly overhead view.''}
\textbf{Analysis:}
The native sea and sky become washed out at 25s, develop vertical stripes by 35s, and exhibit strong yellow-green shifts at 45--55s. The artifacts also affect the character and kimono. \texttt{POT-RAG} preserves the blue sky and sea, distant mountain contours, brown railing, and recognizable kimono patterns as the woman turns.
\par\smallskip
\textbf{Bottom pair.} \textbf{Prompt:}
\textit{``A rotating camera view inside a large New York museum gallery, showcasing a towering stack of vintage televisions. Each TV displays different programs from the 1950s and 1970s, including sci-fi movies, horror films, news broadcasts, static, and a 1970s sitcom. The background features museum lights and exhibits.''}
\textbf{Analysis:}
Over 25--55s, the native scene becomes increasingly dark and dominated by neon-like screen colors, obscuring the initially visible indoor gallery structure. \texttt{POT-RAG} retains a brighter exhibition space in which ceiling lights and stacked television casings remain visible as the camera rotates.
}
\label{fig:additional_qualitative_causal_forcing}
\end{figure}

Complementing the prompt-switching examples in Fig.~\ref{fig:qualitative_corgi_chef}
(Sec.~\ref{sec:qualitative}), Figs.~\ref{fig:additional_qualitative_self_forcing}--\ref{fig:additional_qualitative_causal_forcing}
compare 60s generations from the native Self-Forcing, LongLive,
and Causal-Forcing backbones with their \texttt{POT-RAG} counterparts
under matched generation and sampling settings.
Each pair uses the same fixed prompt throughout generation.
For each example, the caption provides the complete generation
prompt and identifies the visual changes in the top, middle, or
bottom pair, including their locations and displayed timestamps.


